\pdfoutput=1
\documentclass[10pt,twocolumn,letterpaper]{article}
\usepackage{preprint}
\usepackage{colortbl,multirow}
\definecolor{linkblue}{rgb}{0.21,0.49,0.74}
\usepackage[pagebackref,breaklinks,colorlinks,allcolors=linkblue]{hyperref}
\usepackage[capitalize]{cleveref}

\newcommand{\papertitle}{STAGEs: Static-Temporal Adaptive Gaussian Estimation}
\title{\papertitle}
\author{
Yinglong Li$^{1,2}$\quad
Donghui Shen$^{2}$\quad
Xiaoyu Zhang$^{2}$\quad
Zhichao Ye$^{2}$\\
Hongyu Wu$^{1\dagger}$\quad
Lili Wang$^{1}$\quad
Aimin Hao$^{1}$\quad
Guofeng Zhang$^{2,3\dagger}$\quad
Haomin Liu$^{2}$\\[3pt]
{\small $^{1}$State Key Laboratory of Virtual Reality Technology and Systems, Beihang University}\\
{\small $^{2}$InSpatio Research}\quad
{\small $^{3}$State Key Lab of CAD\&CG, Zhejiang University}\\
{\small $^{\dagger}$Corresponding authors.}
}

\begin{document}
\maketitle
\begin{figure*}[!t]
    \centering
    \includegraphics[width=0.85\textwidth]{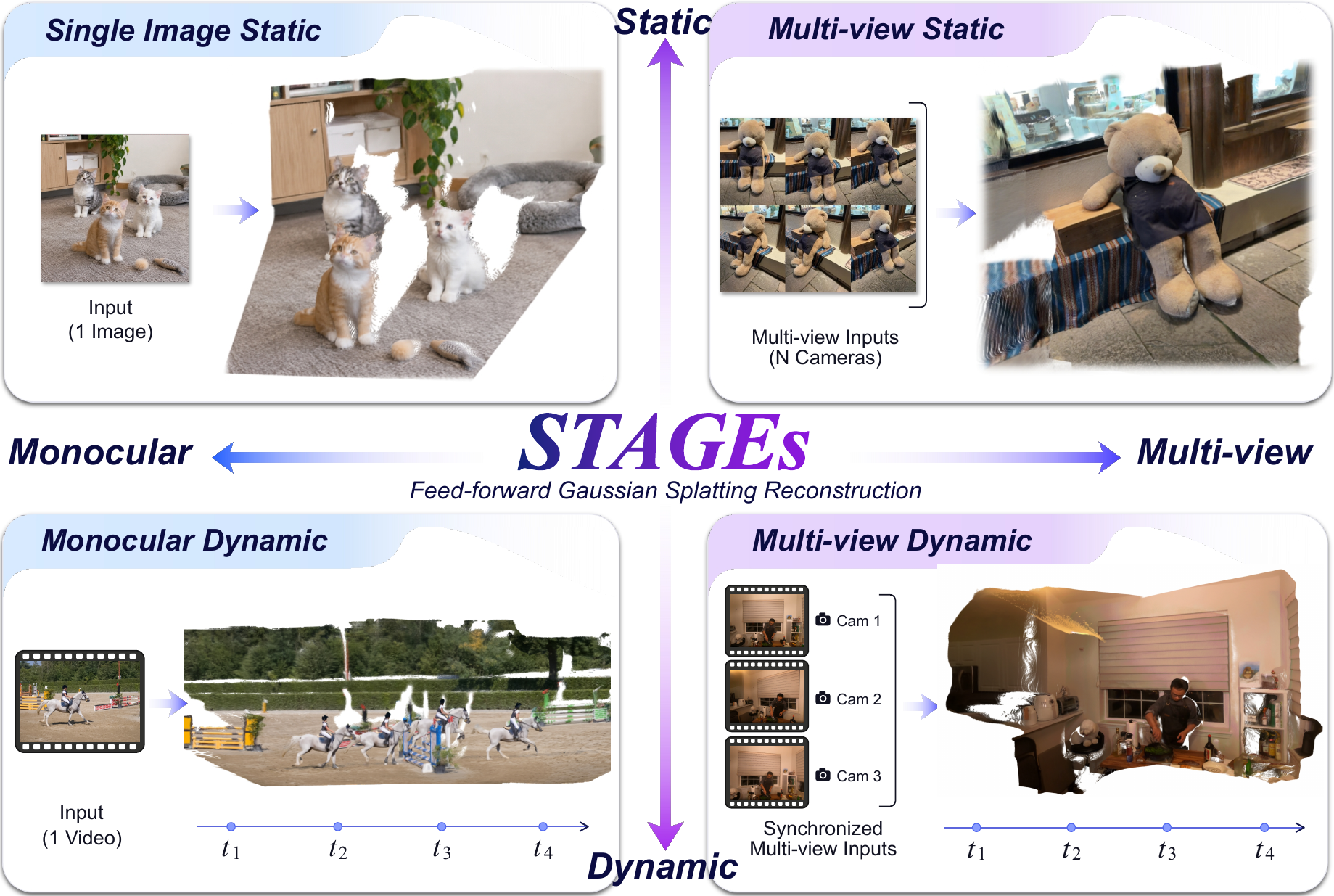}
    \caption{STAGEs unifies feed-forward Gaussian reconstruction from single images, static multi-view images, monocular videos, and synchronized multi-view videos, enabling novel-view rendering of static and dynamic scenes without per-scene optimization.}
    \label{fig:teaser}
\end{figure*}
\begin{abstract}
	Free-viewpoint exploration of dynamic scenes requires temporally faithful reconstruction and coherent appearance under viewpoint changes. We present \textbf{STAGEs}, \textbf{S}tatic-\textbf{T}emporal \textbf{A}daptive \textbf{G}aussian \textbf{Es}timation, a unified feed-forward framework for Gaussian scene reconstruction from single images, static multi-view images, monocular videos, and synchronized multi-view videos, without per-scene optimization. STAGEs estimates cameras and depth with a frozen geometry backbone, then combines geometric features, appearance, and camera rays to predict Gaussian attributes and dynamic probabilities. These probabilities guide static--temporal fusion: static Gaussians are aggregated across views and time, while dynamic Gaussians are fused only within each observed timestamp. Our training objectives encourage coherent surface appearance and complete coverage, reducing fragmented, point-like artifacts during viewpoint changes. The resulting dynamic Gaussian scenes support free-viewpoint navigation at observed times, with adjustable spatial fusion. Experiments demonstrate strong performance in static multi-view and monocular dynamic reconstruction.
    \\Project page: \href{https://inspatio.github.io/stages/}{\small\texttt{https://inspatio.github.io/stages/}}
\end{abstract}
    
\section{Introduction}
\label{sec:intro}

Turning everyday photographs and videos into explorable scenes is a central goal of visual reconstruction. Viewers should be able to move around a scene, inspect its details, and revisit a moving subject at different times. Gaussian splatting~\cite{kerbl2023gaussians} provides an explicit representation for efficient rendering, while feed-forward methods increasingly recover such representations directly from images~\cite{charatan2024pixelsplat,jiang2025anysplat} and videos~\cite{xu2025fourdgt,lin2026movies,balice2026nopo4d}. These advances bring reconstruction closer to ordinary capture settings, where camera parameters may be unavailable and optimizing every new scene is impractical.

However, explorable reconstruction requires more than reproducing observed pixels. First, observations must be shared selectively. Stationary surfaces benefit from evidence collected throughout a video, whereas merging moving objects across time can create blur or ghosting. Reconstructing frames independently instead leaves background evidence fragmented. A unified model must therefore aggregate observations of static content while preserving dynamic content at each moment.

Second, accurate image reconstruction does not ensure continuous surface coverage. Pixel-aligned Gaussian predictors can fit observed pixels with narrow primitives, leaving gaps that become visible as holes and point-like fragments when the viewer moves closer or renders at finer resolution. We observe this behavior in both baselines and our model without auxiliary coverage supervision. Predicted Gaussians must therefore also cover the surfaces between observed samples to maintain coherent appearance under changing viewing conditions.

We present \textbf{STAGEs}, a unified feed-forward framework for static and dynamic Gaussian reconstruction. One model accepts single images, static multi-view images, monocular videos, and synchronized multi-view videos, without supplied camera parameters or per-scene optimization. A frozen geometry backbone~\cite{wang2026vggtomega} estimates cameras and depth, placing Gaussian candidates in a common coordinate system. STAGEs predicts their attributes and foreground probabilities, then fuses static candidates across views and time while combining dynamic candidates only within the same observed timestamp. This yields a shared background and a sequence of dynamic foregrounds. Conditioning attribute prediction on the fusion voxel size further allows the representation density to be adjusted at inference. A frozen point tracker~\cite{karaev2025cotracker3} supplies correspondences for interpolating Gaussian attributes between observations.

Our auxiliary coverage supervision combines two complementary terms. We supervise the reconstruction through shifted and magnified image windows, with targets resampled from the observed images. These windows expose gaps concealed by the original pixel grid without additional high-resolution captures. We combine this supervision with a foreground coverage objective that prevents the background from concealing holes in moving objects. Together, these objectives encourage continuous coverage and preserve detail under changes in viewpoint and rendering resolution.

Experiments demonstrate strong performance in static multi-view and monocular dynamic reconstruction. The same model also supports single-image and synchronized multi-view dynamic reconstruction, which we demonstrate qualitatively.

Our contributions are as follows:
\begin{itemize}
    \item We introduce STAGEs, a unified feed-forward model that reconstructs static and dynamic Gaussian scenes from unposed images and videos through static--temporal fusion, with adjustable representation density and tracking-based temporal interpolation.
    \item We achieve leading performance among the evaluated feed-forward methods in monocular dynamic reconstruction, together with strong static reconstruction quality. The same model also supports single-image and synchronized multi-view dynamic reconstruction.
    \item We combine auxiliary image sampling and foreground coverage supervision to reduce holes and fragmented surfaces, improving rendering quality during free-viewpoint exploration.
\end{itemize}

\section{Related Work}
\label{related_work}

\paragraph{Feed-forward 3D reconstruction.}
Feed-forward methods reconstruct Gaussian scenes directly from images, spanning multi-view approaches such as pixelSplat~\cite{charatan2024pixelsplat} and MVSplat~\cite{chen2024mvsplat} and single-image reconstruction such as SHARP~\cite{mescheder2026sharp}.
Geometry models including DUSt3R~\cite{wang2024dust3r} and VGGT~\cite{wang2025vggt,wang2026vggtomega} support reconstruction from uncalibrated images.
Recent Gaussian predictors, including AnySplat~\cite{jiang2025anysplat}, YoNoSplat~\cite{ye2025yonosplat}, SplatWeaver~\cite{wan2026splatweaver}, QuerySplat~\cite{li2026querysplat}, and InfiniSplat v2~\cite{hu2026infinisplatv2}, further advance reconstruction quality and flexibility.
Sampling-aware rendering is also important for visual quality~\cite{yu2024mipsplatting}.
Across these settings, reconstruction quality depends on both geometric accuracy and surface coverage when rendering novel viewpoints.

\paragraph{Dynamic scene representations.}
Dynamic radiance fields~\cite{pumarola2021dnerf,park2021nerfies,li2021nsff} and Gaussian representations~\cite{luiten2024dynamic,wu2024fourdgs,yang2024deformable,li2024spacetime} enable novel-view rendering of time-varying scenes.
These approaches typically optimize each scene individually.
The broader challenge is to preserve spatial detail and temporal consistency despite motion, occlusion, and incomplete observations.

\paragraph{Feed-forward 4D reconstruction.}
Recent methods extend feed-forward reconstruction to videos, including BTimer~\cite{liang2025btimer}, 4DGT~\cite{xu2025fourdgt}, MoVieS~\cite{lin2026movies}, NeoVerse~\cite{yang2026neoverse}, NoPo4D~\cite{balice2026nopo4d}, C4G~\cite{kim2026c4g}, and TokenGS~\cite{ren2026tokengs}.
Collectively, they advance dynamic Gaussian reconstruction across monocular and multi-view settings, including unposed inputs.
These settings differ in the spatial and temporal evidence available for reconstructing unseen viewpoints.
A common goal is consistent rendering across viewpoints and time under diverse capture conditions.

\section{Method}
\label{method}

\begin{figure*}[t]
    \centering
    \includegraphics[width=0.9\textwidth]{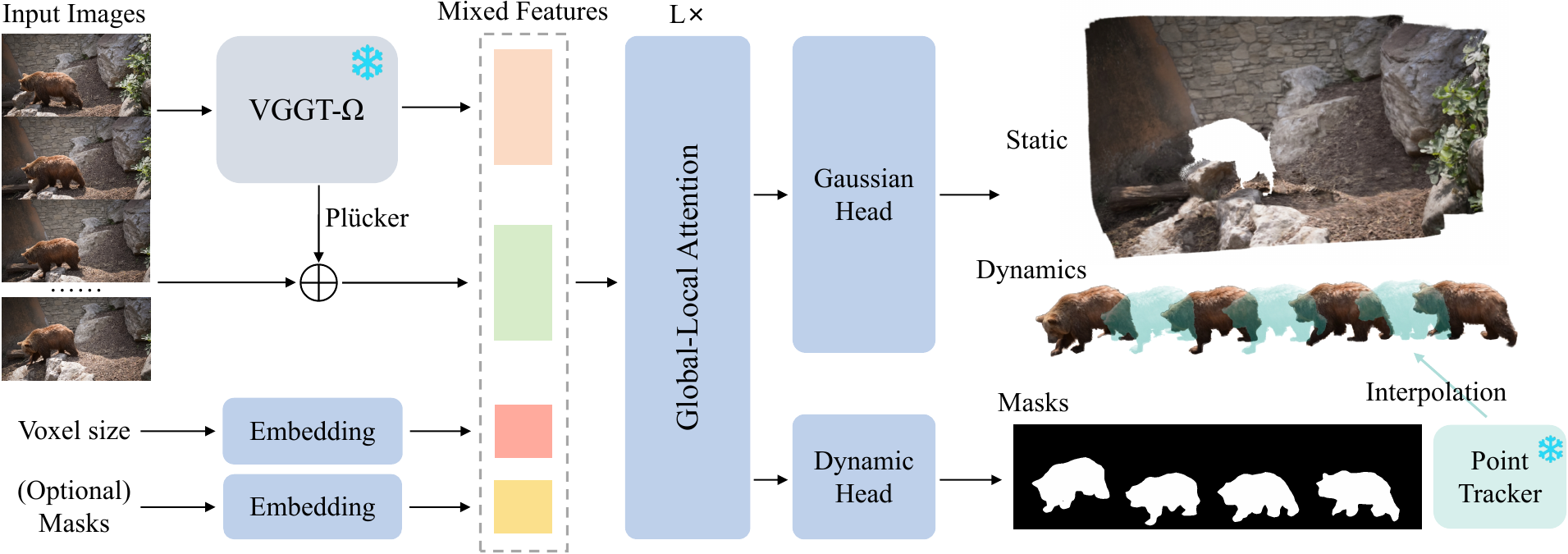}
    \caption{STAGEs overview. A frozen geometry backbone estimates cameras, depth, and features from RGB observations. STAGEs combines these features with appearance, camera rays, and the requested voxel size to predict Gaussian attributes and foreground probabilities. Fusion produces a shared static scene and a dynamic set at each observed time. Point tracking connects adjacent dynamic sets for Gaussian attribute interpolation.}
    \label{fig:overview}
\end{figure*}

\subsection{Overview}
\label{sec:overview}

Given RGB observations $\{(I_i,t_i)\}_{i=1}^{N}$, STAGEs predicts a Gaussian scene for novel-view rendering without per-scene optimization. Camera intrinsics and poses need not be provided. The observations may be a single image, a static multi-view collection, a monocular video, or synchronized multi-view videos, where simultaneous views share the same timestamp $t_i$. The model also accepts optional foreground masks and a voxel size $h$ that controls how densely the scene is represented.

We represent the scene at time $t$ as
\begin{equation}
    \mathcal G(t)=\mathcal G_{\mathrm{s}}\cup\mathcal G_{\mathrm{d}}(t),
    \label{eq:scene_decomposition}
\end{equation}
where $\mathcal G_{\mathrm{s}}$ is shared across time and $\mathcal G_{\mathrm{d}}(t)$ describes the dynamic foreground. Each Gaussian $g=(\mathbf x,\mathbf q,\mathbf s,\alpha,\mathbf c)$ has a center, rotation, axis lengths, opacity, and RGB color. Sharing the static set lets background surfaces accumulate observations throughout a sequence, while separate dynamic sets preserve the foreground at each observed time. For a static scene, $\mathcal G_{\mathrm{d}}(t)$ is empty. A query camera $C$ produces an image $\hat I=\mathcal R(\mathcal G(t),C)$ through Gaussian splatting~\cite{kerbl2023gaussians}.

Figure~\ref{fig:overview} shows the full reconstruction process. A frozen geometry backbone places pixel-aligned Gaussian candidates in a common coordinate system. Conditioned on the requested voxel size, STAGEs predicts their attributes and foreground probabilities for assignment to the static or dynamic component. Fusion combines these candidates into the scene in Eq.~\ref{eq:scene_decomposition}. This directly supports rendering at observed times; point tracking provides correspondences for interpolating the observed dynamic sets.

\subsection{Scene Reconstruction}
\label{sec:scene_reconstruction}

We use frozen VGGT-$\Omega$~\cite{wang2026vggtomega} to jointly estimate cameras, depth, and geometry features from the input images. Backprojecting valid depth pixels gives the candidate centers $\mathbf x$. These centers remain fixed during attribute prediction, so STAGEs builds a renderable representation around the backbone geometry. To retain the appearance of each observation, we add RGB and camera-ray embeddings to the geometry features. The ray embeddings describe each viewing ray in the shared coordinate system. If foreground masks are supplied, their embeddings are added to the same features.

Attribute prediction must also account for the subsequent fusion. Averaging several candidates changes their spatial arrangement but does not automatically give the resulting Gaussian enough extent to cover the merged region. We therefore condition prediction on the requested voxel size. Let $\mathbf F$ denote the combined image features. The conditioned features are
\begin{equation}
    \mathbf F_h=\mathbf F+\operatorname{MLP}\!\left(\log_2\frac{h}{h_0}\right),
    \label{eq:fusion_condition}
\end{equation}
where $h_0$ is a reference voxel size and the embedding is shared across image locations. STAGEs processes these conditioned features with alternating attention across observations and within each image, combining evidence while retaining local structure. The resulting features support both Gaussian attribute prediction---rotation, axis lengths, opacity, and color---and foreground probability estimation at each pixel. Color is view-independent and expressed as a residual to the source RGB value.

At inference, supplied foreground masks assign candidates to the two scene components. When no mask is supplied, STAGEs obtains one by thresholding the predicted foreground probabilities. Here, foreground denotes the content of the dynamic component, even when an object is momentarily still. Static candidates are combined across views and times; dynamic candidates are combined only across views at the same time. Within each group, standard voxel fusion averages the candidates in each occupied cell of side length $h$. Thus, temporal sharing is determined by the grouping, while $h$ controls the amount of spatial fusion.

We vary $h$ during training, using the same value for prediction and fusion and supervising the resulting scene with the same target images. STAGEs can therefore adapt Gaussian attributes to different fusion settings within the training range. Larger voxels generally give a more compact representation. At inference, foreground and background may use different voxel sizes: two prediction passes reuse the same backbone output and a shared foreground assignment, then each component is fused at its requested size. This allows, for example, a detailed foreground with a coarser background, without retraining.

\subsection{Temporal Interpolation}
\label{sec:temporal_interpolation}

To render between observations at $t_a$ and $t_b$, frozen CoTracker3~\cite{karaev2025cotracker3} tracks representative source pixels of fused dynamic Gaussians in both directions within each camera stream. Backprojecting the tracked pixels with estimated cameras and depths gives 3D displacements. Reciprocal reliable tracks define one-to-one Gaussian pairs, checked for geometric and covariance consistency and fixed throughout the interval.

Let $u=(t-t_a)/(t_b-t_a)$. Each accepted pair contributes one Gaussian, whose center, opacity, linear-RGB color, and covariance are interpolated as
\begin{equation}
    \theta(u)=(1-u)\theta_a+u\theta_b,
    \quad \theta\in\{\mathbf x,\alpha,\mathbf c,\Sigma\}.
    \label{eq:temporal_transport}
\end{equation}
Covariance decomposition recovers the rotation and positive axis lengths, and color is converted back to sRGB. Interpolating the actual fused endpoint centers preserves the reconstructed geometry at observed times.

Unmatched Gaussians follow their tracked displacements while fading out from the left or in from the right. With $w(u)=3u^2-2u^3$, their positions and opacities are
\begin{equation}
\begin{aligned}
 \mathbf x_L(u)&=\mathbf x_a+u\Delta\mathbf x_{a\rightarrow b},
 &\alpha_L(u)&=(1-w(u))\alpha_a,\\
 \mathbf x_R(u)&=\mathbf x_b+(1-u)\Delta\mathbf x_{b\rightarrow a},
 &\alpha_R(u)&=w(u)\alpha_b.
\end{aligned}
\label{eq:temporal_fade}
\end{equation}
Their other attributes retain the source values. Failed tracks borrow motion from reliable neighbors in the same foreground region, or remain stationary if none exist. The static scene is unchanged. This construction preserves observed endpoint scenes and avoids a midpoint switch, without retraining; it does not enforce velocity continuity across intervals.

\subsection{Training}
\label{sec:method_training}

We train STAGEs jointly on static scenes, monocular videos, and synchronized multi-view videos, keeping the geometry backbone frozen. Static scenes use input and additional target views; dynamic scenes use rendering supervision at observed times. Additional static targets enter a separate backbone pass to estimate their cameras, which are aligned to the input coordinate system. Their features and Gaussian candidates do not enter scene prediction.

\paragraph{Image reconstruction.}
For a rendered image, the reconstruction objective is
\begin{equation}
    \mathcal L_{\mathrm{image}}=\mathcal L_1
    +\lambda_s\mathcal L_{\mathrm{SSIM}}
    +\lambda_p\mathcal L_{\mathrm{LPIPS}}
    +\lambda_a\mathcal L_{\alpha}.
    \label{eq:image_loss}
\end{equation}
Here, $\mathcal L_1$ is mean absolute RGB error, $\mathcal L_{\mathrm{SSIM}}=(1-\mathrm{SSIM})/2$, and $\mathcal L_{\mathrm{LPIPS}}$ is perceptual distance~\cite{zhang2018perceptual}. The coverage term $\mathcal L_{\alpha}=\mathrm{BCE}(A,1)$ encourages rendered alpha $A$ to cover valid pixels. Image losses exclude invalid regions; static targets outside the input time span additionally require geometric support from the input observations.

\paragraph{Mask prediction.}
When complete foreground masks are available, we provide them as an input condition with probability $0.5$ per training scene. Without this condition, STAGEs predicts foreground masks from the images and is supervised with a class-balanced binary cross-entropy loss $\mathcal L_{\mathrm{cls}}$ on reliable labels. Supplying the masks disables this classification loss. Reliable ground-truth masks remain available for scene assignment and rendering supervision in both cases, so withholding the input condition trains the model to operate without masks at inference.

\paragraph{Auxiliary coverage supervision.}
Pixel-aligned Gaussians can fit observed pixels while leaving gaps that become visible under changes in viewpoint or rendering resolution. We address this incomplete surface coverage with a unified auxiliary objective combining high-resolution image sampling and foreground coverage supervision. The two losses jointly encourage continuous coverage beyond the original pixel grid while preventing the background from concealing foreground holes.

For high-resolution image sampling, we render an auxiliary window using shifted and magnified camera intrinsics, and bilinearly resample its target from the original image. Applying Eq.~\ref{eq:image_loss} gives $\mathcal L_{\mathrm{sample}}$. The window changes where the same scene is sampled, exposing gaps between source pixels without requiring additional high-resolution images.

Total alpha alone cannot distinguish a covered foreground from a hole filled by the background. Let $A_{\mathrm d}$ denote the dynamic Gaussians' visible contribution under full-scene alpha compositing. Wherever a reliable mask $M$ contains foreground, we use
\begin{equation}
    \ell_{\mathrm{fg}}=-\frac{\sum_p M(p)\log A_{\mathrm d}(p)}{\sum_p M(p)},
    \label{eq:foreground_loss}
\end{equation}
where $p$ indexes pixels. This requires the dynamic component itself to cover the foreground. We pool the original views in this calculation and evaluate the auxiliary window separately. Their weighted mean defines $\mathcal L_{\mathrm{fg}}$, omitting either term when it contains no foreground.

Together, these two complementary losses form the auxiliary coverage objective:
\begin{equation}
    \mathcal L_{\mathrm{aux}}=\lambda_{\mathrm{sample}}\mathcal L_{\mathrm{sample}}
    +\lambda_{\mathrm{fg}}\mathcal L_{\mathrm{fg}}.
\label{eq:auxiliary_loss}
\end{equation}

\paragraph{Overall objective.}
The complete training objective is
\begin{equation}
    \mathcal L=\mathcal L_{\mathrm{image}}
    +\lambda_{\mathrm{cls}}\mathcal L_{\mathrm{cls}}
    +\mathcal L_{\mathrm{aux}}.
\label{eq:total_loss}
\end{equation}
The point tracker is used only at inference. Architecture specifications, sampling settings, and loss weights are given in the supplementary material.

\section{Experiments}
\label{experiments}

\begin{table*}[t]
    \centering
    \caption{Quantitative results on DyCheck, DAVIS, and NVIDIA Dynamic Scene. $\dagger$: temporal interpolation; $\ddagger$: novel-view synthesis. The best and second-best scores are marked in \textbf{bold} and \underline{underline}, respectively.}
    \label{tab:dynamic_results}
    \begingroup
    \footnotesize
    \setlength{\tabcolsep}{3pt}
    \renewcommand{\arraystretch}{1.15}
    \begin{tabular*}{\textwidth}{@{\extracolsep{\fill}}l*{12}{c}@{}}
        \toprule
        \multirow{2}{*}[-0.5ex]{Method} & \multicolumn{3}{c}{DyCheck $\dagger$} & \multicolumn{3}{c}{DyCheck $\ddagger$} & \multicolumn{3}{c}{DAVIS $\dagger$} & \multicolumn{3}{c}{NVIDIA Dynamic Scene $\ddagger$} \\
        \cmidrule(lr){2-4} \cmidrule(lr){5-7} \cmidrule(lr){8-10} \cmidrule(lr){11-13}
        & PSNR $\uparrow$ & SSIM $\uparrow$ & LPIPS $\downarrow$
        & PSNR $\uparrow$ & SSIM $\uparrow$ & LPIPS $\downarrow$
        & PSNR $\uparrow$ & SSIM $\uparrow$ & LPIPS $\downarrow$
        & PSNR $\uparrow$ & SSIM $\uparrow$ & LPIPS $\downarrow$ \\
        \midrule
        4DGT~\cite{xu2025fourdgt} & 17.7281 & 0.4769 & 0.2632 & 11.8469 & 0.3505 & 0.5120 & 15.9105 & 0.4089 & 0.4668 & 13.6823 & 0.3335 & 0.4865 \\
        MoVieS~\cite{lin2026movies} & 17.2736 & 0.5278 & 0.2372 & 15.4727 & \underline{0.5689} & \underline{0.2582} & \underline{20.5014} & \underline{0.6418} & 0.1605 & \underline{19.6694} & \underline{0.6509} & \underline{0.1648} \\
        NeoVerse~\cite{yang2026neoverse} & \underline{20.2830} & \underline{0.6040} & \underline{0.1546} & 9.9225 & 0.4142 & 0.4536 & 20.4828 & 0.5672 & \underline{0.1528} & 15.5674 & 0.5158 & 0.2145 \\
        NoPo4D~\cite{balice2026nopo4d} & 18.1167 & 0.5319 & 0.2203 & 15.0748 & 0.5559 & 0.2955 & 19.3221 & 0.4958 & 0.2180 & 18.6337 & 0.5270 & 0.1738 \\
        C4G~\cite{kim2026c4g} & 17.7268 & 0.4637 & 0.4521 & \underline{15.9062} & 0.5194 & 0.4754 & 15.5092 & 0.3633 & 0.7462 & 16.0230 & 0.4042 & 0.5116 \\
        Ours & \textbf{22.1900} & \textbf{0.7281} & \textbf{0.1357} & \textbf{17.4485} & \textbf{0.6208} & \textbf{0.2092} & \textbf{22.0819} & \textbf{0.6825} & \textbf{0.1511} & \textbf{22.8015} & \textbf{0.6980} & \textbf{0.0941} \\
        \bottomrule
    \end{tabular*}
    \endgroup
\end{table*}

\begin{figure*}[t]
    \centering
    \includegraphics[width=\textwidth]{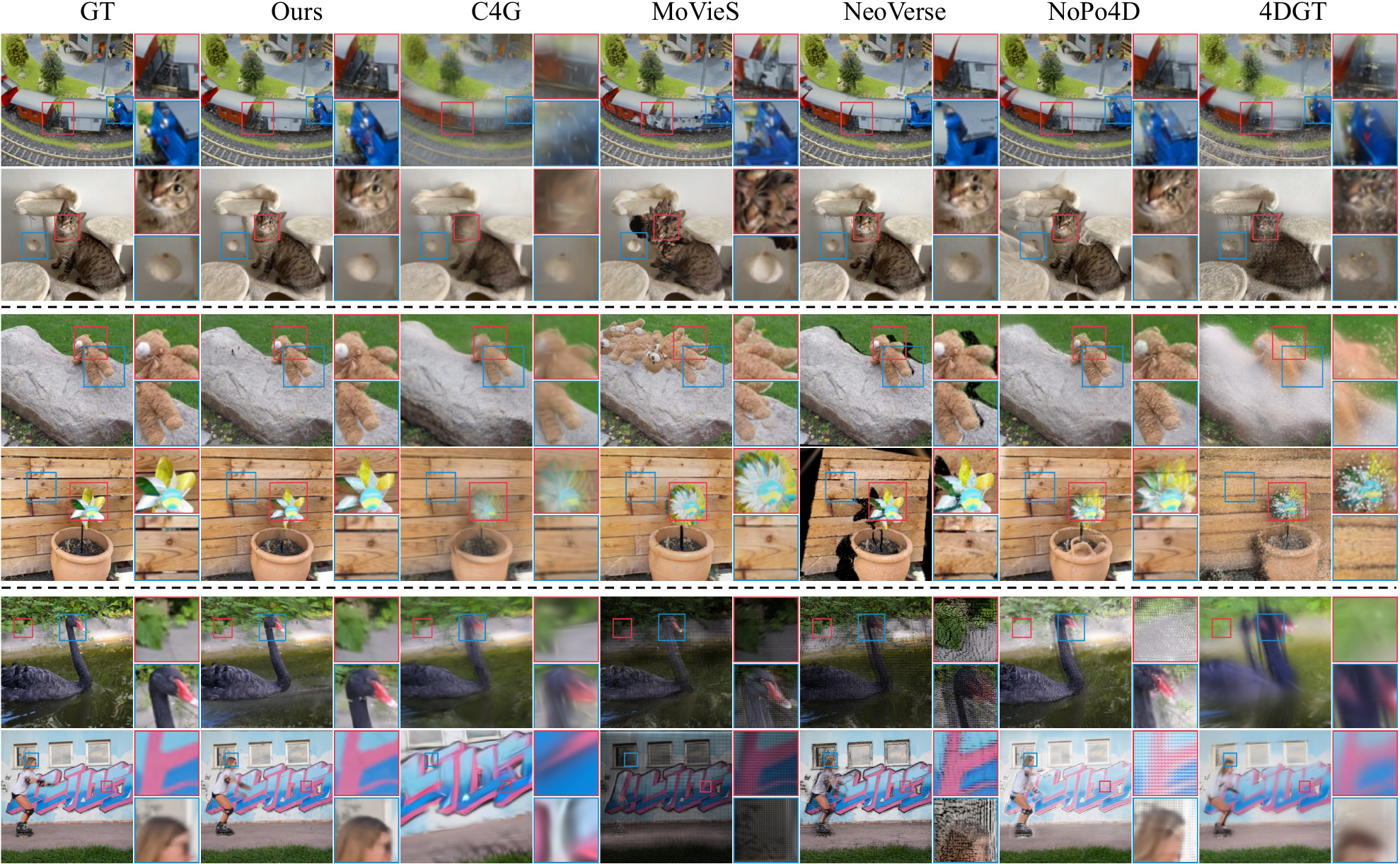}
    \caption{Qualitative comparison of monocular feed-forward dynamic Gaussian reconstruction. The top two rows show temporal interpolation, the middle two rows show novel-view synthesis, and the bottom two rows show direct rendering at $4\times$ resolution. For the bottom rows, the GT column shows bicubic enlargement of the evaluation reference. The enlarged regions highlight ghosting, incomplete surfaces, and sampling artifacts; STAGEs preserves more coherent appearance and coverage.}
    \label{fig:dynamic_qualitative}
\end{figure*}

\subsection{Implementation Details}
\label{sec:implementation}

\paragraph{Datasets and sampling.}
We jointly train on static and dynamic scenes. Static data comprise DL3DV~\cite{ling2024dl3dv}, uCO3D~\cite{liu2025uco3d}, ScanNet++~\cite{yeshwanth2023scannetpp}, MVS-Synth~\cite{huang2018deepmvs}, WildRGB-D~\cite{xia2024wildrgbd}, Hypersim~\cite{roberts2021hypersim}, and TartanAir V2~\cite{wang2020tartanair}. Dynamic data comprise Dynamic Replica~\cite{karaev2023dynamicstereo}, PointOdyssey~\cite{zheng2023pointodyssey}, BEDLAM~\cite{black2023bedlam}, Syn4D~\cite{jiang2026syn4d}, SynthVerse~\cite{zhao2026synthverse}, and Kubric~\cite{greff2022kubric}, with Dynamic Replica and Syn4D also providing synchronized multi-view sequences. We randomly sample 1--24 input views, vary image aspect ratios at an approximate area of $512^2$ pixels, apply random color augmentation consistently across each scene, and sample voxel sizes within $[0.001,0.004]$ in backbone coordinates.

\paragraph{Training strategy.}
We use pretrained VGGT-$\Omega$~\cite{wang2026vggtomega} as the frozen geometry backbone and train STAGEs for 100K iterations on 16 NVIDIA H100 GPUs. We use AdamW with a peak learning rate of $10^{-4}$, weight decay $0.05$, and $\beta=(0.9,0.95)$, following a cosine OneCycle schedule with a 3\% warm-up. Training uses a global batch size of 16 scenes (one per GPU) and BF16 mixed precision. Gradients are clipped to a norm of 1, and an exponential moving average of the trainable parameters is maintained with decay $0.9999$. Architecture and loss settings are provided in the supplementary material.

\begin{table*}[t]
    \centering
    \caption{Pose-free static reconstruction results. We compare methods within the pixel-aligned group and across all methods. \textbf{Bold} and \underline{underline} mark the best and second-best results within the pixel-aligned group; \smash{\colorbox[RGB]{220,237,250}{light blue}} marks the best result across all methods.}
    \label{tab:static_results}
    \begingroup
    \definecolor{staticbest}{RGB}{220,237,250}
    \footnotesize
    \setlength{\tabcolsep}{2pt}
    \renewcommand{\arraystretch}{1.15}
    \begin{tabular*}{\textwidth}{@{\extracolsep{\fill}}lc*{12}{c}@{}}
        \toprule
        \multirow{2}{*}[-0.5ex]{Method} & \multirow{2}{*}[-0.5ex]{\shortstack{Pixel-\\aligned}} & \multicolumn{3}{c}{DL3DV-Evaluation} & \multicolumn{3}{c}{ScanNet++} & \multicolumn{3}{c}{ETH3D} & \multicolumn{3}{c}{NRGBD} \\
        \cmidrule(lr){3-5} \cmidrule(lr){6-8} \cmidrule(lr){9-11} \cmidrule(lr){12-14}
        & & PSNR $\uparrow$ & SSIM $\uparrow$ & LPIPS $\downarrow$
        & PSNR $\uparrow$ & SSIM $\uparrow$ & LPIPS $\downarrow$
        & PSNR $\uparrow$ & SSIM $\uparrow$ & LPIPS $\downarrow$
        & PSNR $\uparrow$ & SSIM $\uparrow$ & LPIPS $\downarrow$ \\
        \midrule
        QuerySplat & $\times$ & \cellcolor{staticbest}23.0833 & \cellcolor{staticbest}0.7508 & 0.2316 & \cellcolor{staticbest}24.5991 & \cellcolor{staticbest}0.8470 & 0.2168 & \cellcolor{staticbest}19.7863 & \cellcolor{staticbest}0.6511 & 0.4243 & \cellcolor{staticbest}26.8730 & 0.8541 & 0.1964 \\
        \specialrule{0.8pt}{0.5ex}{0.7ex}
        AnySplat & $\checkmark$ & 19.2179 & 0.6024 & 0.2596 & 19.1868 & 0.7123 & 0.2506 & 12.7341 & 0.4391 & 0.5041 & 21.3772 & 0.7137 & 0.2213 \\
        YoNoSplat & $\checkmark$ & \underline{20.6376} & 0.6462 & 0.2367 & 19.9052 & 0.6956 & 0.2602 & \underline{16.7580} & \underline{0.5245} & \underline{0.4515} & 17.3518 & 0.5612 & 0.4446 \\
        SplatWeaver & $\checkmark$ & 20.0171 & 0.6497 & 0.2442 & 20.9247 & 0.7759 & 0.2219 & 13.2147 & 0.4447 & 0.5072 & 23.0408 & 0.7837 & 0.2026 \\
        InfiniSplatV2 & $\checkmark$ & 20.5924 & \underline{0.7062} & \underline{0.2284} & \underline{21.9316} & \underline{0.8127} & \underline{0.2188} & 16.0382 & 0.5144 & 0.4784 & \textbf{26.1325} & \cellcolor{staticbest}\textbf{0.8566} & \cellcolor{staticbest}\textbf{0.1343} \\
        Ours & $\checkmark$ & \textbf{21.9858} & \textbf{0.7474} & \cellcolor{staticbest}\textbf{0.2030} & \textbf{22.9340} & \textbf{0.8414} & \cellcolor{staticbest}\textbf{0.1748} & \textbf{18.8246} & \textbf{0.6317} & \cellcolor{staticbest}\textbf{0.3588} & \underline{25.7681} & \underline{0.8486} & \underline{0.1588} \\
        \bottomrule
    \end{tabular*}
    \endgroup
\end{table*}

\begin{figure*}[t]
    \centering
    \includegraphics[width=\textwidth,pagebox=cropbox]{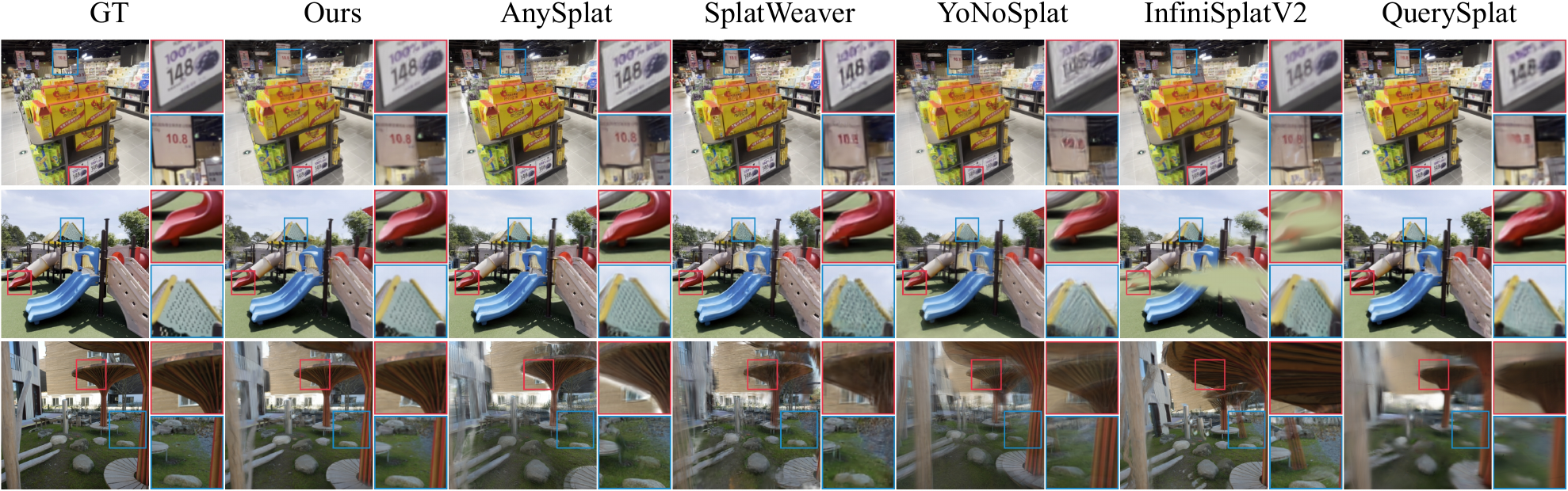}
    \caption{Qualitative comparison of pose-free static Gaussian reconstruction. Colored boxes indicate regions enlarged to the right of each rendering. STAGEs preserves fine text and structural details, with fewer blurred or distorted regions than the compared methods.}
    \label{fig:static_qualitative}
\end{figure*}

\subsection{Monocular Dynamic Gaussian Reconstruction}
\label{sec:monocular_dynamic}

We evaluate monocular dynamic scene reconstruction through temporal interpolation and novel-view synthesis on DyCheck~\cite{gao2022dycheck}, DAVIS~\cite{perazzi2016davis}, and NVIDIA Dynamic Scene~\cite{yoon2020dynamic}. For temporal interpolation, we uniformly sample 48 frames per DyCheck scene and 24 per DAVIS sequence as input, and evaluate the reconstructed scene at the remaining intermediate timestamps. For novel-view synthesis, we render from held-out cameras at input timestamps on DyCheck and NVIDIA, using all 12 provided monocular frames as input for NVIDIA. These two tasks assess the reconstruction of scene dynamics between observations and its spatial consistency across viewpoints, respectively. All methods receive the full original images resized to their respective model input resolutions, with dimensions aligned to each model's patch size, and render at a common short-side resolution of 224 pixels for evaluation. STAGEs uses model-predicted foreground masks throughout evaluation, without dataset masks as reconstruction inputs. We report scene-averaged PSNR, SSIM, and LPIPS.

We compare STAGEs with 4DGT~\cite{xu2025fourdgt}, MoVieS~\cite{lin2026movies}, NeoVerse~\cite{yang2026neoverse}, NoPo4D~\cite{balice2026nopo4d}, and C4G~\cite{kim2026c4g} using their released implementations and weights. NeoVerse uses only its feed-forward reconstruction branch. We set the voxel size of STAGEs to $h=0.001$. All pose-free methods predict input poses from input images alone using their own camera estimators. We fit a $\operatorname{Sim}(3)$ transform from the dataset-provided input poses to each method's predicted poses and apply it to the dataset target poses to obtain rendering cameras. Reconstruction remains pose-free; reference poses are used only for evaluation alignment. Further evaluation settings are provided in the supplementary material. STAGEs achieves stronger overall reconstruction quality than the compared methods (Table~\ref{tab:dynamic_results}).

Figure~\ref{fig:dynamic_qualitative} shows that STAGEs produces fewer ghosting artifacts and clearer object boundaries, as illustrated by the teddy bear and windmill examples. Pixel-aligned methods such as MoVieS, NeoVerse, and NoPo4D can produce plausible images at the evaluation resolution while leaving gaps in Gaussian surface coverage, a limitation that can become apparent during free-viewpoint exploration. The bottom two rows probe this limitation by rendering the same reconstructions at $4\times$ resolution. In the swan and graffiti examples, finer image sampling exposes holes and fragmented structures in several baselines, whereas STAGEs maintains more continuous coverage and appearance consistent with the reference. Scene walkthrough comparisons across methods are provided in Sec.~\ref{supp:scene_walkthrough} of the supplementary material.

\subsection{Static Gaussian Reconstruction}
\label{sec:static_reconstruction}

We evaluate pose-free static reconstruction on DL3DV-Evaluation~\cite{ling2024dl3dv}, ScanNet++~\cite{yeshwanth2023scannetpp}, ETH3D~\cite{schoeps2017eth3d}, and NRGBD~\cite{azinovic2022neuralrgbd}. DL3DV-Evaluation is an independent evaluation collection distinct from the DL3DV-10K training corpus; ScanNet++ uses held-out validation scenes. We randomly sample 300 cases per dataset, reserving four non-input images per case for evaluation. Sampling and camera-estimation protocols are detailed in Sec.~\ref{supp:static_evaluation}. Images are center-cropped to squares and resized to each method's native input resolution. Reconstructions are directly rendered at $256\times256$ for PSNR, SSIM, and LPIPS evaluation against common references, averaging first over targets and then equally over cases.

We compare STAGEs with QuerySplat~\cite{li2026querysplat}, AnySplat~\cite{jiang2025anysplat}, YoNoSplat~\cite{ye2025yonosplat}, SplatWeaver~\cite{wan2026splatweaver}, and InfiniSplatV2~\cite{hu2026infinisplatv2}, using released implementations and weights. STAGEs uses static fusion with $h=0.001$.

Table~\ref{tab:static_results} reports both pixel-aligned and overall comparisons, showing that STAGEs is also among the strongest pixel-aligned methods for static reconstruction while supporting dynamic scenes. PSNR and SSIM are highly sensitive to small pixel displacements, as discussed in detail by SHARP~\cite{mescheder2026sharp}. We observe a smoothing tendency in non-pixel-aligned reconstruction: freeing primitives from source pixels, as in QuerySplat and TokenGS~\cite{ren2026tokengs}, allows them to average across misaligned observations, reducing pixel errors at the expense of fine detail. This trade-off is reflected in QuerySplat's higher PSNR and SSIM but worse LPIPS than STAGEs, whose sharper text and structures are evident in Figure~\ref{fig:static_qualitative}.

\begin{table*}[!t]
    \centering
    \caption{Component ablations on static and dynamic reconstruction, using $h=0.001$. We compare learned position offsets and removal of auxiliary coverage supervision with our full model. $\dagger$: temporal interpolation; $\ddagger$: novel-view synthesis. Best scores within each dataset are marked in \textbf{bold}.}
    \label{tab:position_refinement}
    \begingroup
    \footnotesize
    \setlength{\tabcolsep}{2pt}
    \renewcommand{\arraystretch}{1.15}
    \begin{tabular*}{\textwidth}{@{\extracolsep{\fill}}l*{12}{c}@{}}
        \toprule
        \multirow{2}{*}[-0.5ex]{Static} & \multicolumn{3}{c}{DL3DV-Evaluation} & \multicolumn{3}{c}{ScanNet++} & \multicolumn{3}{c}{ETH3D} & \multicolumn{3}{c}{NRGBD} \\
        \cmidrule(lr){2-4} \cmidrule(lr){5-7} \cmidrule(lr){8-10} \cmidrule(lr){11-13}
        & PSNR $\uparrow$ & SSIM $\uparrow$ & LPIPS $\downarrow$
        & PSNR $\uparrow$ & SSIM $\uparrow$ & LPIPS $\downarrow$
        & PSNR $\uparrow$ & SSIM $\uparrow$ & LPIPS $\downarrow$
        & PSNR $\uparrow$ & SSIM $\uparrow$ & LPIPS $\downarrow$ \\
        \midrule
        w/ position offsets & 21.7018 & 0.7371 & 0.2181 & 22.6595 & 0.8373 & 0.1861 & \textbf{19.0227} & \textbf{0.6403} & 0.3590 & 25.5782 & 0.8415 & 0.1765 \\
        w/o aux. & 21.1071 & 0.7163 & 0.2335 & 22.5507 & 0.8306 & 0.1910 & 18.5394 & 0.6158 & 0.3810 & 24.9604 & 0.8339 & 0.1830 \\
        ours & \textbf{21.9858} & \textbf{0.7474} & \textbf{0.2030} & \textbf{22.9340} & \textbf{0.8414} & \textbf{0.1748} & 18.8246 & 0.6317 & \textbf{0.3588} & \textbf{25.7681} & \textbf{0.8486} & \textbf{0.1588} \\
        \midrule
        \multirow{2}{*}[-0.5ex]{Dynamic} & \multicolumn{3}{c}{DyCheck $\dagger$} & \multicolumn{3}{c}{DyCheck $\ddagger$} & \multicolumn{3}{c}{DAVIS $\dagger$} & \multicolumn{3}{c}{NVIDIA Dynamic Scene $\ddagger$} \\
        \cmidrule(lr){2-4} \cmidrule(lr){5-7} \cmidrule(lr){8-10} \cmidrule(lr){11-13}
        & PSNR $\uparrow$ & SSIM $\uparrow$ & LPIPS $\downarrow$
        & PSNR $\uparrow$ & SSIM $\uparrow$ & LPIPS $\downarrow$
        & PSNR $\uparrow$ & SSIM $\uparrow$ & LPIPS $\downarrow$
        & PSNR $\uparrow$ & SSIM $\uparrow$ & LPIPS $\downarrow$ \\
        \midrule
        w/ position offsets & 21.9107 & 0.7246 & 0.1429 & \textbf{17.4959} & 0.6206 & \textbf{0.2088} & 22.0681 & 0.6817 & 0.1544 & 22.6734 & 0.6919 & 0.0964 \\
        w/o aux. & 20.5143 & 0.6830 & 0.1743 & 17.0110 & 0.6035 & 0.2375 & 21.5821 & 0.6586 & 0.1652 & 22.1828 & 0.6730 & 0.0962 \\
        ours & \textbf{22.1900} & \textbf{0.7281} & \textbf{0.1357} & 17.4485 & \textbf{0.6208} & 0.2092 & \textbf{22.0819} & \textbf{0.6825} & \textbf{0.1511} & \textbf{22.8015} & \textbf{0.6980} & \textbf{0.0941} \\
        \bottomrule
    \end{tabular*}
    \endgroup
\end{table*}

\begin{figure}[!t]
    \centering
    \includegraphics[width=\columnwidth]{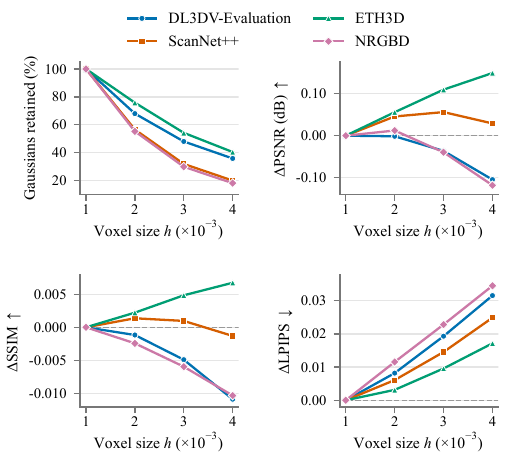}
    \caption{Effect of voxel size on Gaussian retention (top left), PSNR (top right), SSIM (bottom left), and LPIPS (bottom right), relative to $h=0.001$.}
    \label{fig:voxel_size_ablation}
\end{figure}

\begin{figure}[!t]
    \centering
    \includegraphics[width=\columnwidth,pagebox=cropbox]{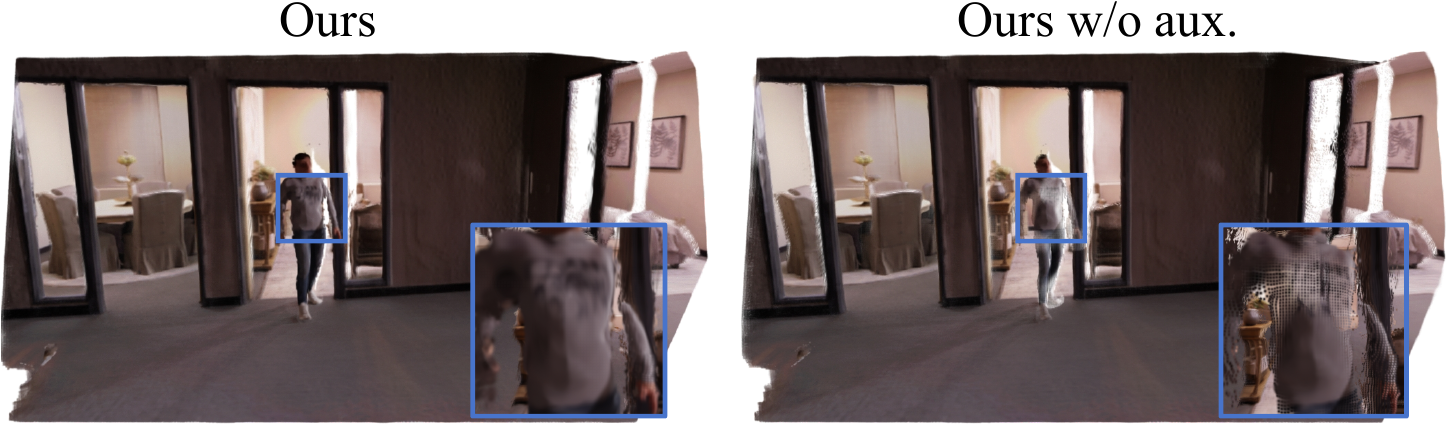}
    \caption{Effect of auxiliary coverage supervision. The enlarged regions show more continuous surface coverage with auxiliary coverage supervision (left) and visible grid-like gaps without it (right).}
    \label{fig:auxiliary_ablation}
\end{figure}

\subsection{Additional Results}
\label{sec:reconstruction_showcase}

We additionally demonstrate single-image and synchronized multi-view dynamic reconstruction qualitatively, using the same model weights. Figure~\ref{fig:teaser} illustrates the supported input modes. Section~\ref{supp:reconstruction_showcase} of the supplementary material provides further qualitative views of the reconstructed Gaussian scenes across all four input modes, including static multi-view and monocular dynamic reconstruction, to illustrate their appearance during free-viewpoint exploration.

\subsection{Ablation Studies}
\label{sec:ablation}

\paragraph{Voxel size.}
We vary $h$ from 0.001 to 0.004 at inference on the four static benchmarks, applying each size to both attribute prediction and voxel fusion. Figure~\ref{fig:voxel_size_ablation} shows that larger voxels yield more compact representations: $h=0.004$ reduces Gaussian counts by 59.5--81.8\% relative to $h=0.001$. Across the tested sizes, PSNR and SSIM change by at most 0.15 dB and 0.011, respectively, while LPIPS consistently worsens as $h$ increases. Larger voxels can even improve both PSNR and SSIM, as on ETH3D. This seemingly counterintuitive trend is consistent with the smoothing effect discussed for non-pixel-aligned methods in Sec.~\ref{sec:static_reconstruction}: smoothing can reduce pixel errors caused by misalignment at the expense of fine detail. Thus, voxel size provides an inference-time trade-off between representation size and perceptual quality without retraining.

\paragraph{Gaussian position refinement.}
We predict per-pixel 3D offsets under reconstruction supervision. A scaled $\tanh$ bounds each offset component to $\pm0.002$ in backbone coordinates before addition to the backprojected centers. Table~\ref{tab:position_refinement} shows that keeping XYZ fixed gives better overall results on both static and dynamic reconstruction, consistent with the findings of InfiniSplatV2~\cite{hu2026infinisplatv2}.

\paragraph{Auxiliary coverage supervision.}
Removing auxiliary coverage supervision ($\mathcal L_{\mathrm{aux}}=0$; w/o aux.), including both terms in Eq.~\ref{eq:auxiliary_loss}, improves reconstruction metrics on the training set, yet consistently degrades performance across static and dynamic evaluation settings (Table~\ref{tab:position_refinement}). This discrepancy suggests that accurate fitting of training observations alone does not ensure a representation that generalizes: auxiliary coverage supervision constrains Gaussian coverage beyond what is required to reproduce the observed pixels. Its benefit also extends to free-viewpoint navigation. Figure~\ref{fig:auxiliary_ablation} shows visible grid-like gaps on the person without auxiliary coverage supervision, while the full model maintains more continuous surface coverage as the camera departs from the input views.

\section{Conclusion}
\label{conclusion}

We presented STAGEs, a unified feed-forward framework for Gaussian scene reconstruction from static images and dynamic videos, supporting both monocular and multi-view inputs without known cameras or per-scene optimization. Its static--temporal fusion aggregates background observations across views and time while preserving a separate dynamic representation at each observed timestamp. Voxel-conditioned attribute prediction enables control over representation size at inference, while auxiliary coverage supervision encourages coherent surfaces under changes in viewpoint and rendering resolution. Tracking-based Gaussian attribute interpolation further supports rendering between observations. Experiments demonstrate strong performance in static multi-view and monocular dynamic reconstruction. The same model also supports single-image and synchronized multi-view dynamic reconstruction, as illustrated qualitatively. STAGEs thus brings static and dynamic scene reconstruction into a single framework for free-viewpoint exploration.

\section*{LLM Usage Statement}
OpenAI Codex (GPT-6) was used to help organize and draft the Method and Experiments sections and their supplement from implementation code, technical documentation, evaluation records, and comparison figures, check consistency between the description and the implementation, and assist with reference lookup and LaTeX editing. This assistance did not generate experimental measurements.

{
	\small
	\bibliographystyle{ieeenat_fullname}
    \bibliography{STAGEs}
}
\clearpage
\appendix
\setcounter{page}{1}
\renewcommand{\thepage}{S\arabic{page}}
\setcounter{equation}{0}
\renewcommand{\theequation}{S\arabic{equation}}
\setcounter{table}{0}
\renewcommand{\thetable}{S\arabic{table}}
\maketitlesupplementary

\section{Network Details}
\label{supp:network}

All geometric quantities use the frozen backbone's coordinate system. Table~\ref{tab:supp_architecture} summarizes the trainable modules.

\subsection{Features and attention}

Frozen VGGT-$\Omega$ provides cameras, depth, and features from layers 4, 11, 17, and 23 (zero-based). We average the four patch feature maps at width 2048. Separate patch embeddings for RGB and Pl\"ucker rays use convolutions with kernel and stride 16, followed by LayerNorm. For camera center $\mathbf o$ and unit ray direction $\mathbf d$, the ray channels are $[\mathbf o\times\mathbf d,\mathbf d]$. Geometry, RGB, ray, optional mask, and voxel-size embeddings are added elementwise.

\begin{table}[ht]
\centering
\caption{Architecture of the trainable modules in STAGEs. Global attention spans all input patches; local attention operates within each image.}
\label{tab:supp_architecture}
\small
\begin{tabular}{@{}ll@{}}
\toprule
Component & Setting \\
\midrule
Patch size & $16\times16$ \\
Token width & 2048 \\
Global--local layers & 2 \\
Attention heads & 16 \\
MLP hidden width & 8192 \\
Decoder projection & $2048\rightarrow512$ \\
Pixel decoder widths & $512\rightarrow256\rightarrow128\rightarrow64$ \\
Output channels & 12 \\
Mask adapter & $1\rightarrow2048$ \\
Voxel adapter & $1\rightarrow128\rightarrow2048$ \\
Trainable parameters & 209,033,676 \\
\bottomrule
\end{tabular}
\end{table}

Global attention spans all observations; local attention operates within each image. Blocks use pre-LayerNorm, residual connections, per-head Q/K normalization, and GELU MLPs. After projection to 512 channels, features are bilinearly upsampled and decoded by three $3\times3$ convolutions with GELU, followed by a $1\times1$ output layer. The first decoder convolution uses 32-group GroupNorm.

Mask conditioning averages the binary mask within each patch and applies a linear adapter; absent masks contribute zero. The voxel adapter uses $h_0=0.002$ and a hidden SiLU activation. The mask adapter and final voxel-adapter layer are zero-initialized.

\subsection{Gaussian parameters}

For depth $D$, intrinsics $K$, and camera-to-world transform $(R,\mathbf t)$, the center at pixel $\tilde{\mathbf p}$ is
\begin{equation}
    \mathbf x=R\bigl(D(\mathbf p)K^{-1}\tilde{\mathbf p}\bigr)+\mathbf t.
\end{equation}
We retain valid image pixels with finite centers and positive finite depth. The 12 output channels encode a normalized quaternion (4), log axis lengths (3), opacity (1), RGB residual (3), and foreground logit (1). Axis lengths use an exponential activation capped at $0.1$; opacity and foreground probability use sigmoid activations. For source color $I$ and residual $r$, $c=\operatorname{clip}(I+0.5\tanh r,0,1)$. Covariance is formed from the quaternion rotation and squared axis lengths. Colors are view-independent.

\section{Fusion and Rendering}
\label{supp:fusion}

\paragraph{Grouping and reduction.}
A candidate at $\mathbf x$ belongs to voxel $\lfloor\mathbf x/h\rfloor$. Static candidates share one group across views and time; dynamic candidates are grouped by observation timestamp, with object IDs separating groups when available. Within each occupied voxel, centers, axis lengths, opacity, and RGB are averaged equally. Quaternion signs are aligned before averaging and normalization. Discrete grouping is detached, while continuous averages remain differentiable. Each fused Gaussian retains a representative source pixel and the full candidate-to-Gaussian mapping for tracking and correspondence.

Reliable ground-truth masks determine training assignments, with a one-pixel routing dilation; classification uses the original labels. At inference, optional supplied masks or predicted probabilities thresholded at $0.5$ determine foreground assignments. Static inputs use the static group. All reported STAGEs evaluations use predicted masks for dynamic routing and no dataset foreground masks as model inputs.

\paragraph{Voxel settings.}
Training uses $h=0.001$ with probability $0.5$ and a uniform draw from $[0.001,0.004]$ otherwise. The same value conditions prediction and fusion. Different foreground and background sizes at inference reuse the backbone output in two attribute-prediction passes with a shared assignment; each component uses its corresponding attributes and fusion size. Evaluations use $h=0.001$.

\paragraph{Rendering.}
We use gsplat~\cite{ye2024gsplat}, compositing colors in linear RGB and converting the result back to sRGB. A binary dynamic indicator is composited alongside RGB to obtain the dynamic component's visible contribution,
\begin{equation}
 A_{\mathrm d}(p)=\sum_k \mathbb{1}[g_k\in\mathcal G_{\mathrm d}]\,a_k(p)\prod_{j<k}(1-a_j(p)),
\end{equation}
where $a_k(p)$ is the opacity of the $k$th depth-sorted Gaussian. The transmittance includes both static and dynamic Gaussians.

\section{Interpolation Details}
\label{supp:interpolation}

\paragraph{Fixed correspondences.}
Frozen CoTracker3 tracks representative source pixels bidirectionally within each camera stream. Direct tracks must have reliable visibility and confidence, valid foreground depths, and consistent local depth. Tracked pixels map to fused endpoint Gaussians through the candidate-to-Gaussian mapping. Reciprocal reliable matches form fixed one-to-one pairs, with consistent object IDs when available. Pair acceptance checks endpoint position residuals, bidirectional displacement consistency, and covariance compatibility. Unreliable pairs remain unmatched; missing displacements are filled from reliable neighbors in the same foreground region or set to zero.

\paragraph{Continuous evaluation.}
For each accepted pair, Eq.~\ref{eq:temporal_transport} interpolates the actual fused centers, opacity, linear-RGB color, and covariance. The interpolated covariance is decomposed into rotation and positive axis lengths. Unmatched endpoint Gaussians move with their estimated displacements and fade according to Eq.~\ref{eq:temporal_fade}, keeping their other attributes fixed. Correspondences and interval membership remain fixed throughout evaluation; original observation times return the original reconstructed sets. Static Gaussians are unchanged. This yields a continuous opacity-weighted representation within each interval, without requiring persistent identities across the video. Occlusions and inaccurate tracks can still cause ghosting, and velocity need not be continuous across interval boundaries.

\section{Training Details}
\label{supp:training}

\subsection{Inputs and supervision}

Training samples static, monocular dynamic, and synchronized multi-view dynamic scenes with probabilities $0.50$, $0.45$, and $0.05$. Static inputs contain 1--24 images; monocular dynamic inputs contain 8--24 frames. Multi-view dynamic inputs use two or three synchronized cameras, at least eight times per camera, and at most 24 images in total. Images target an area of $512^2$ pixels, with randomized aspect ratios and dimensions divisible by 16. All images in a scene share color augmentation.

Static rendering supervision uses up to two input views and two additional target views; dynamic supervision uses up to four input views at observed times. A separate backbone pass estimates additional static target cameras and aligns them to the input coordinate system. Target features do not enter Gaussian prediction. Losses use valid image regions, with static targets outside the input time span additionally requiring geometric support from an input view.

Complete foreground masks are supplied as an input condition with probability $0.5$ per scene. Without this condition, classification uses reliable labels with a positive-class weight equal to the negative-to-positive pixel ratio clipped to $[1,20]$. Supplying masks disables classification loss, while reliable ground-truth masks supervise routing and rendering in both cases. Static scenes provide all-zero foreground labels.

\subsection{Auxiliary coverage supervision and loss weights}

The image-loss weights in Eq.~\ref{eq:image_loss} are $\lambda_s=0.2$, $\lambda_p=0.2$, and $\lambda_a=0.1$. SSIM uses an $11\times11$ Gaussian window with standard deviation $1.5$; LPIPS uses frozen VGG features. Losses are averaged over valid regions.

Each scene adds one auxiliary window from a randomly selected supervised view. Magnification is sampled uniformly from $\{1,2,4,8,16,32\}$. Offsets are drawn from $(\pm0.5,0)$, $(0,\pm0.5)$, and $(\pm0.5,\pm0.5)$ in source-pixel units; magnifications above one also allow zero offset. The window retains the original image dimensions, with a uniformly sampled location on the magnified canvas.

For horizontal magnification $m$, crop origin $l$, and offset $d_x$, the transformed camera and target coordinate are
\begin{equation}
\begin{split}
 f'_x&=m f_x,\qquad c'_x=m(c_x+0.5-d_x)-0.5-l,\\
 x&=(u+l+0.5)/m-0.5+d_x.
\end{split}
\end{equation}
The vertical direction follows the same rule. Targets are bilinearly sampled from the original images, using the same image-loss weights. This supervision improves coverage under denser sampling without adding high-frequency information.

Foreground coverage pools original supervised views and treats the auxiliary window as a separate collection. Their losses are combined with weights 1 and $0.5$, normalized over collections containing foreground. Auxiliary coverage supervision in Eq.~\ref{eq:auxiliary_loss} uses $\lambda_{\mathrm{sample}}=0.5$ and $\lambda_{\mathrm{fg}}=0.1$; the classification weight is $\lambda_{\mathrm{cls}}=0.2$. Optimization follows Sec.~\ref{sec:implementation}; the geometry backbone remains frozen, and the tracker is used only at inference.

\section{Dynamic Evaluation Details}
\label{supp:dynamic_evaluation}

\paragraph{Inputs and rendering.}
All methods use identical input frame indices and evaluation targets. DAVIS includes its 30 training and 20 validation sequences. Full original images are resized to each model's input resolution with patch-aligned dimensions, preserving the complete field of view. All methods render at a common short-side resolution of 224 pixels with the original aspect ratio.

\paragraph{Cameras and masks.}
All pose-free methods reconstruct from input images using their own predicted input poses. For evaluation, we fit a $\operatorname{Sim}(3)$ transform from the dataset-provided poses of the input views to the predicted input poses, then transform the dataset-provided target poses into the reconstruction coordinate system. DAVIS does not provide camera poses, so we use VGGT-$\Omega$ to estimate a common set of reference poses for all methods. These reference poses do not enter pose-free reconstruction; only input images contribute Gaussian features and tracking correspondences. Methods requiring camera inputs use dataset calibration where available and VGGT-$\Omega$ estimates for DAVIS. STAGEs uses predicted foreground masks; dataset foreground masks are not reconstruction inputs.

\paragraph{Metrics.}
DyCheck novel-view metrics use its official co-visibility masks; NVIDIA visibility is estimated from VGGT-$\Omega$ geometry. These masks select scored pixels only. Evaluation masks use nearest-neighbor resizing. Dynamic SSIM uses the DyCheck partial-convolution formulation, and LPIPS uses AlexNet features. Scores are averaged over targets within each scene and then equally over scenes; PSNR is averaged in dB. Input-view reconstructions are excluded from temporal-interpolation targets.

\paragraph{Denser rendering.}
We select up to ten targets per scene with a fixed seed shared across methods, yielding 721 targets across 73 scenes. Existing representations and cameras are reused at four times each output dimension. References are bicubic enlargements of the evaluation targets. This comparison assesses coverage under denser sampling.

\section{Static Evaluation Details}
\label{supp:static_evaluation}

\paragraph{Shared sampling.}
Each dataset contributes 300 fixed cases, with four distinct evaluation images excluded from each input set. All methods share the same cases. The cases cover 53 DL3DV-Evaluation scenes, 48 ScanNet++ scenes, 13 ETH3D scenes, and nine NRGBD scenes. Metrics are averaged over targets within each case and then equally over cases.

\paragraph{DL3DV-Evaluation and ScanNet++.}
DL3DV-Evaluation uses the \texttt{images\_4} collection; ScanNet++ uses iPhone RGB frames from validation scenes. Each case samples 2--24 input images. For $N$ inputs, window spans are sampled from $[2(N-1),11(N-1)]$ frames for DL3DV and $[25(N-1),50(N-1)]$ for ScanNet++, capped by sequence length. Uniform input indices are perturbed by up to three and ten frames, respectively. Four non-input targets are sampled within the input span using a viewing-angle prior favoring smaller angles to the nearest input. Dataset cameras guide sampling and evaluation-camera alignment; corrupted images and videos are excluded.

\paragraph{ETH3D and NRGBD.}
ETH3D uses undistorted DSLR images, with 4--24 inputs and four targets sampled without replacement, subject to scene size. NRGBD uses 4--24 inputs separated by 50--100 original frames, subject to sequence length; four non-input targets are sampled within the input span.

\paragraph{Cameras and scoring.}
All pose-free methods predict input poses using their own camera estimators from input images alone. We fit a $\operatorname{Sim}(3)$ transform from the dataset-provided poses of the input views to these predicted poses, then apply it to the dataset-provided target poses to obtain rendering cameras in each reconstruction coordinate system. Dataset poses are not supplied to the reconstruction models, and target images do not enter reconstruction or pose prediction. Each method receives the same central square field of view at its native input resolution. References are bilinearly resized with antialiasing to $512\times512$ and then $256\times256$. Predictions are rendered directly at $256\times256$, and scored using PSNR, Gaussian-window SSIM, and VGG-based LPIPS.

\section{Ablation Settings and Limitations}
\label{supp:ablation_scope}

The voxel-size study changes the predictor condition and fusion grid together on the four static benchmarks. The position-offset variant adds a learned residual bounded to $\pm0.002$ per coordinate before fusion. The variant without auxiliary coverage supervision removes $\mathcal L_{\mathrm{aux}}$ in Eq.~\ref{eq:auxiliary_loss}, jointly disabling auxiliary image sampling and foreground coverage while retaining the original image and classification objectives.

Depth and camera errors from the frozen backbone can propagate to reconstruction and tracking. Incorrect foreground assignments can mix moving content across time, while occlusions and nonlinear motion can limit interpolation. View-independent color does not model view-dependent appearance. The coverage objectives improve supervised regions but do not guarantee complete unseen surfaces.

\begin{figure*}[!tp]
    \centering
    \includegraphics[width=0.68\textwidth]{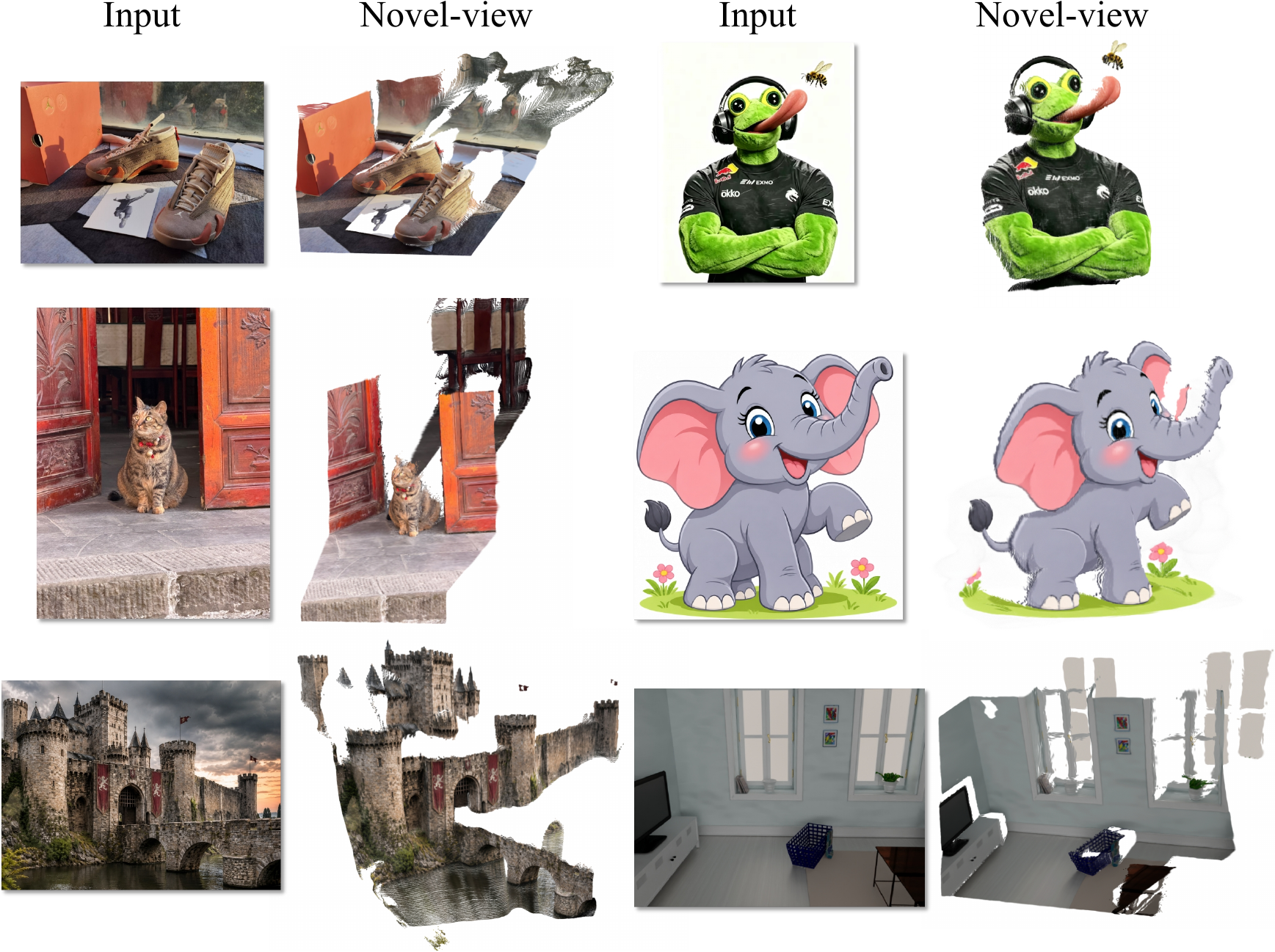}
    \caption{Single-image reconstruction. Each pair shows an input image and a novel-view rendering of the reconstructed Gaussians.}
    \label{fig:supp_single}

    \vspace{1em}
    \includegraphics[width=0.80\textwidth]{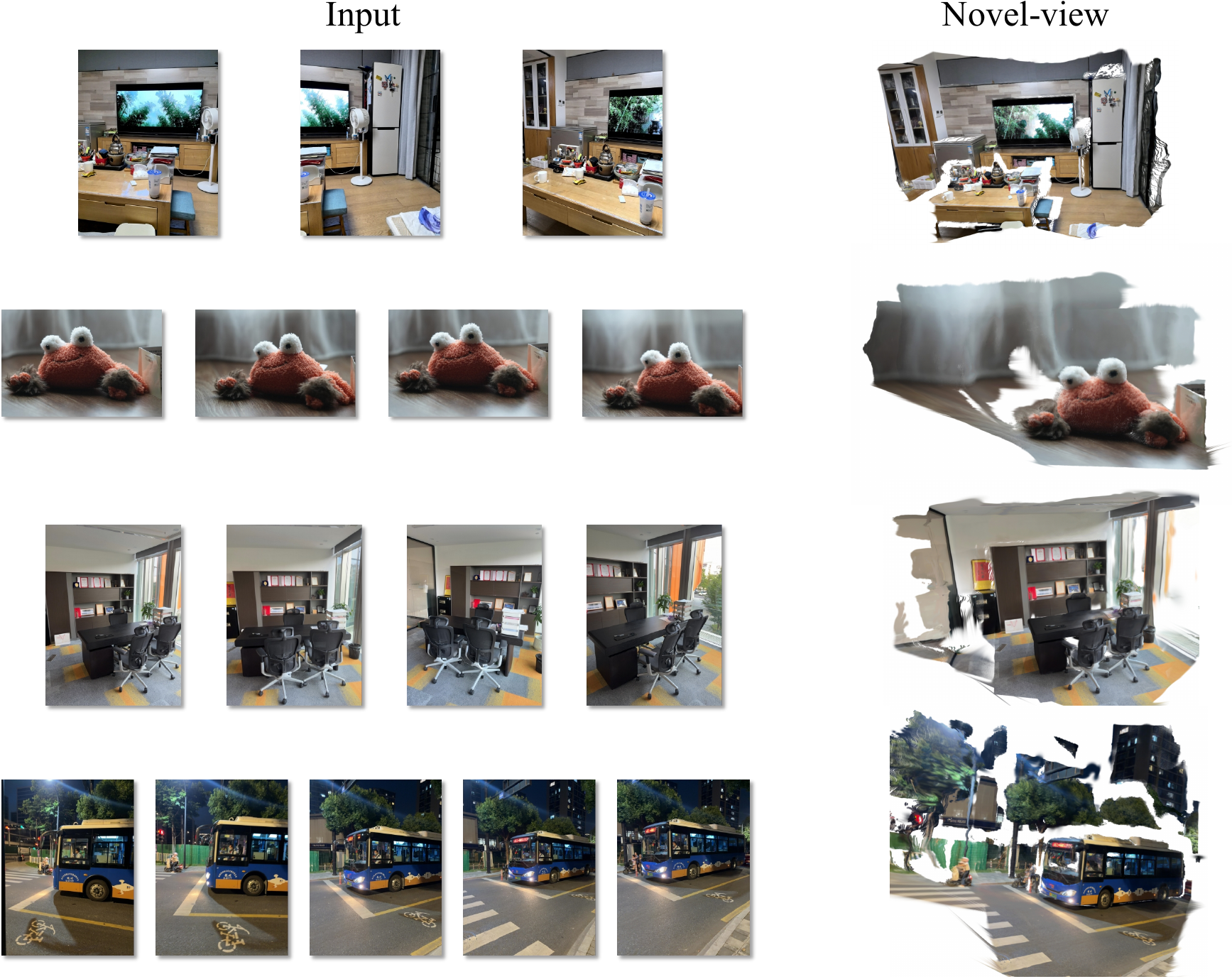}
    \caption{Static multi-view reconstruction. Each row shows input views on the left and a novel-view rendering of their fused Gaussian representation on the right.}
    \label{fig:supp_static}
\end{figure*}

\begin{figure*}[!tp]
    \centering
    \includegraphics[width=0.85\textwidth]{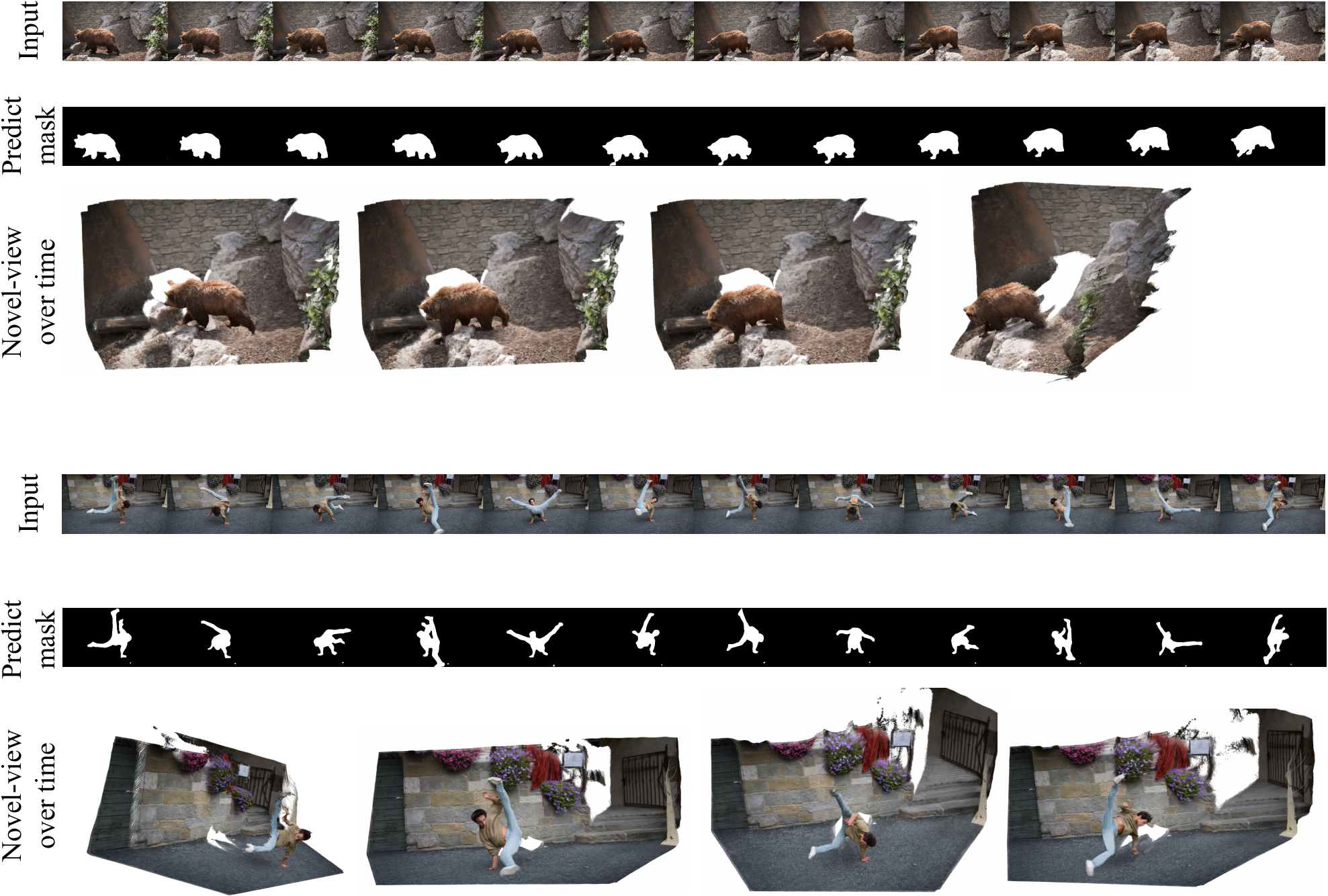}
    \caption{Monocular video reconstruction. For each sequence, we show input frames, predicted foreground masks, and novel-view renderings over time. Moving foreground content is reconstructed at each timestamp alongside a shared static background.}
    \label{fig:supp_dynamic}
\end{figure*}

\section{Additional Reconstruction Results}
\label{supp:reconstruction_showcase}

This section complements Figure~\ref{fig:teaser} with additional feed-forward reconstruction examples from single images, static multi-view images, and monocular videos.

\paragraph{Single images.}
Figure~\ref{fig:supp_single} pairs each input image with a novel-view rendering. The examples include photographs, stylized characters, and an indoor scene, illustrating reconstruction from a single observation across varied appearances and scene layouts.

\paragraph{Static multi-view images.}
Figure~\ref{fig:supp_static} shows input views and novel-view renderings of indoor, object-centric, and outdoor scenes. Observations from different viewpoints are fused into a shared static Gaussian representation for rendering beyond the input cameras.

\paragraph{Monocular videos.}
Figure~\ref{fig:supp_dynamic} presents input frames, predicted foreground masks, and novel-view renderings over time. The bear and dancer sequences illustrate the separation of moving subjects from a shared static background, allowing viewpoint changes while retaining the subjects' changing poses.

\section{Scene Walkthrough Comparisons}
\label{supp:scene_walkthrough}

\begin{figure*}[!tp]
    \centering
    \includegraphics[width=0.95\textwidth]{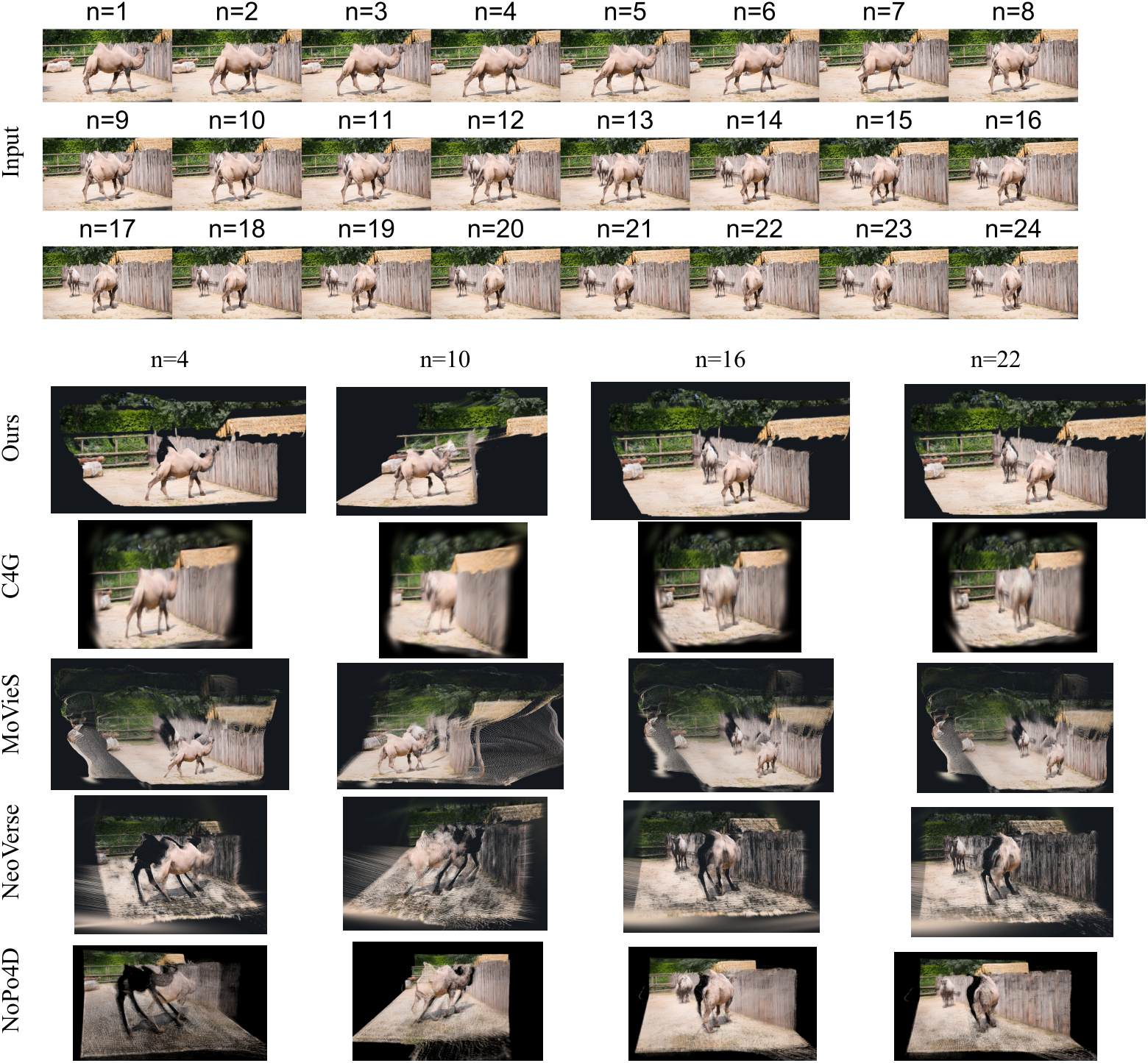}
    \caption{Scene walkthrough comparison on a monocular camel sequence. Top: the 24 input frames, indexed by $n$. Bottom: novel-view renderings at $n=4,10,16,22$ (columns) from STAGEs, C4G, MoVieS, NeoVerse, and NoPo4D (rows). The views reveal differences in foreground shape, background structure, and surface coverage during scene exploration.}
    \label{fig:supp_walkthrough}
\end{figure*}

Figure~\ref{fig:supp_walkthrough} complements Sec.~\ref{sec:monocular_dynamic} with a scene walkthrough comparison on a monocular camel sequence. The top panel shows the 24 input frames, and the rows below compare STAGEs with C4G~\cite{kim2026c4g}, MoVieS~\cite{lin2026movies}, NeoVerse~\cite{yang2026neoverse}, and NoPo4D~\cite{balice2026nopo4d} at four selected timestamps from novel viewpoints.

The walkthrough exposes artifacts that are less apparent near the input views, including blurred boundaries, stretched structures, and gaps in surface coverage. In this example, STAGEs retains a clearer foreground silhouette and more continuous ground and fence regions as the viewpoint and subject pose change. Unobserved regions remain incomplete, particularly around scene boundaries.

\end{document}